\pdfoutput=1
\documentclass{midl}

\usepackage{booktabs}
\usepackage{siunitx}

\graphicspath{{figures/}}

\jmlryear{2027}
\makeatletter
\let\midl@tps\ps@jmlrtps
\renewcommand*{\ps@jmlrtps}{\midl@tps\let\@oddhead\@empty\let\@evenhead\@empty}
\makeatother

\title[Deep stages of MAE 3D U-Nets]{The deepest stage of masked-autoencoder 3D U-Nets is dead or bypassed: implications for medical image foundation models}

\author{\Name{Ricky Walsh\nametag{$^{1}$}} \Email{ricky.walsh@ukbonn.de}\\
\Name{Aditya Rastogi\nametag{$^{1}$}} \\
\Name{Constantin {Ulrich Harsy}\nametag{$^{2}$}}\\
\Name{Philipp Vollmuth\nametag{$^{1,2}$}} \Email{philipp.vollmuth@ukbonn.de}\\
\addr $^{1}$ Division for Computational Radiology \& Clinical AI (CCIBonn.ai), Department of Neuroradiology, University Hospital Bonn, Bonn, Germany \\
\addr $^{2}$ Division of Medical Image Computing, German Cancer Research Center (DKFZ), Heidelberg, Germany
}

\usepackage{multirow}   
\usepackage{longtable}  
\begin{document}

\maketitle

\begin{abstract}
Masked-autoencoder (MAE) pretraining underlies many state-of-the-art medical image foundation models. In a survey of 50 public 3D foundation models, we found that six have a dead deepest encoder stage, i.e., the weights received no effective gradient during pretraining and only shrank under weight decay. All six are CNNs pretrained with plain U-Net skip connections and an SGD recipe, and five of them are MAEs. In controlled pretraining runs on brain MRI, we found that the stage died only with both SGD and plain skips; with AdamW, mask-token skips or no skips, it trained. We examined the effect on three segmentation and three classification tasks, and found no evidence that dead deep stages affected downstream performance after full fine-tuning. However, the scale of the pretrained deep weights affected how much the weights moved under different fine-tuning recipes -- AdamW fine-tuning overwrote small SGD-pretrained weights, whereas SGD fine-tuning left large AdamW-pretrained deep weights almost unchanged. Moreover, linear probes using the output of the dead deepest stage of the nnFoundation CNN performed no better than probes on a randomly initialised encoder (mean AUROC 0.59 vs. 0.60), whereas probes on its earlier stages were among the best of all tested models (AUROC 0.75). We recommend checking pretrained encoders for dead stages, probing from earlier stages where one is found, and taking the pretrained weight scale into account when choosing a fine-tuning optimiser recipe. \footnote{Code: \url{https://github.com/CCI-Bonn/dead-stages-MAE}}
\end{abstract}

\begin{keywords}
masked autoencoders, self-supervised pretraining, 3D segmentation, U-Net.
\end{keywords}

\section{Introduction}
\label{sec:intro}

Medical image foundation models have progressed significantly in recent years, and show promising results across many medical image analysis tasks. These models are typically pretrained on large datasets of unlabelled images, and one of the most popular pretraining objectives is masked autoencoding (MAE) \citep{he2022mae}. In particular, MAEs based on convolutional neural networks (CNNs) have typically given strong results on dense tasks such as segmentation \citep{wald2024openmind,ulrich2026nnfoundation}. However, these encoders have shown less compelling results on global tasks such as classification. For instance, in nnFoundation, a pretrained vision transformer (ViT) significantly outperformed its CNN counterpart on classification tasks \citep{ulrich2026nnfoundation}. 

We find that the deepest encoder stages of MAE-pretrained 3D U-Nets are often dead or bypassed, which may partly explain the weak performance of CNNs on global tasks. In a survey of 50 public 3D medical foundation models, six have a dead deepest stage, i.e., the parameters did not learn during pretraining and simply shrank under weight decay. All six are CNNs pretrained with nnU-Net's SGD recipe \citep{isensee2021nnunet} and plain U-Net skip connections, and five of them are MAEs.

Previous studies have noted that such skip connections can reduce the reliance of the decoder on deep encoder features by providing direct access to shallower representations \citep{zhang2023dive,zhou2023pcrlv2}. Approaches have been proposed to mitigate this issue, such as SparK, which replaces skip-connection features at masked spatial locations with learned mask tokens \citep{tian2023spark}. These studies did not show, however, that part of the encoder of some medical image foundation models does not train at all, nor do they examine the contribution of the optimiser used during pretraining to the emergence of dead stages. Furthermore, a thorough investigation of the consequences of dead stages for downstream tasks has yet to be conducted.

We address these questions with controlled pretraining and fine-tuning experiments on brain MRI. Our contributions are:
\begin{enumerate}
  \renewcommand{\labelenumi}{(\roman{enumi})}\renewcommand{\labelenumii}{(\alph{enumii})}
  \setlength{\itemsep}{0pt}\setlength{\parskip}{0pt}
  \item We propose a set of simple diagnostics to identify dead stages (weight scale, a structure index and an ablation of the stage) and apply them to 50 public foundation models.
  \item In a controlled comparison of two optimiser recipes (SGD and AdamW) and three types of skip connection (plain, mask-token and none) for MAE pretraining, we show that the deepest stage dies only with SGD and plain skips.
  \item We examine the consequences for three segmentation and three classification tasks, and show that:
  \begin{enumerate}
    \setlength{\itemsep}{0pt}\setlength{\parskip}{0pt}
    \item For classification, avoiding a dead stage can improve linear probe performance by a large margin through feature extraction from earlier stages of the encoder, as we observed for nnFoundation$_\text{CNN}$, in particular.
    \item For segmentation, the choice of fine-tuning optimiser and recipe should consider the pretrained weight scale. AdamW overwrites small SGD-pretrained weights during fine-tuning, whereas SGD leaves large AdamW-pretrained deep weights almost unchanged.
  \end{enumerate}
\end{enumerate}

\section{Methods}
\label{sec:methods}

\subsection{Survey of existing foundation models}

We collected 50 publicly released checkpoints of 3D medical foundation models: 19 CNNs of the nnU-Net family pretrained with nnU-Net's SGD recipe, and 31 models pretrained with other recipes. The checkpoints are listed in the appendix (\tableref{tab:survey}). For every checkpoint we computed the diagnostic metrics below for each encoder stage, and found that six checkpoints have a dead deepest stage. All of these checkpoints are CNNs with plain skip connections and were trained with SGD. Moreover, five of the eight CNNs in the survey whose pretraining included an MAE stage with plain skip connections have a dead deepest stage. The three exceptions were trained in two stages with an additional pretraining objective on features from all encoder stages. Based on the observations from this survey, we carried out controlled pretraining and fine-tuning experiments, as outlined in \sectionref{sec:pretraining} and \sectionref{sec:downstream}.

\subsection{Diagnostic metrics}
\label{sec:diagnostics}

\paragraph{Weight scale} The root mean square (RMS) of a convolutional weight tensor divided by its RMS under PyTorch's default initialisation.
\paragraph{Structure index} We adapt the Marchenko--Pastur soft rank from \citet{martin2021implicit} and extend it to convolution weight tensors. We define the \textit{structure index} as the largest singular value of the tensor, reshaped to a matrix, divided by the upper edge of the Marchenko--Pastur law for a random matrix of the same size and RMS. It is close to 1 for large, i.i.d. matrices; values above 1 indicate the presence of learned structure.
\paragraph{Dead stage} A parameter that receives no effective gradient from the loss simply decays over the course of training due to weight decay. We call a stage\footnote{A \emph{stage} is the group of consecutive encoder layers that operate at one spatial resolution. The encoders studied here have six stages, numbered 0 to 5 from the shallowest to the deepest.} \emph{dead} when it carries only this weight-decay signature: its convolutional weights share one common scale, and its InstanceNorm gains are identical across channels and have shrunk by the same factor as the weights. In our own pretraining runs, such a stage also has a structure index of 1.0. More details on the checks for a dead stage are in the appendix (\sectionref{ref:app-diagnostics}).
\paragraph{Deepest-stage ablations} We measured the rise in masked-reconstruction loss on 200 held-out volumes under two conditions. \textit{Residual off}: the convolutional branch of every residual block in the deepest encoder stage was set to zero, so that only the shortcut paths of the blocks remained. This tests how much the stage's convolutions contribute to the reconstruction objective. \textit{Zeroed}: the output of the deepest stage was replaced by zeros, which tests how much the decoder relies on that output.
\paragraph{Rotation} The angle between a convolutional weight tensor before and after fine-tuning; near 0$^\circ$ the pretrained weights are retained, near 90$^\circ$ they have been overwritten.

\subsection{Pretraining runs}
\label{sec:pretraining}

All runs trained the ResEnc-L U-Net of nnU-Net \citep{isensee2021nnunet,isensee2024revisited} as a masked autoencoder, with 75\% of $16^3$-voxel blocks masked and the mean squared error computed on the masked voxels. Following the OpenMind schedule, each run trained for 250,000 steps with a batch size of 8 on $160^3$-voxel patches at 1\,mm isotropic spacing, using 66,357 volumes of the OpenMind dataset (T1w, T2w and FLAIR).

We varied two factors. (i) \emph{Optimiser}: SGD as used by OpenMind and nnFoundation \citep{wald2024openmind,ulrich2026nnfoundation} (peak learning rate (LR) $10^{-2}$, Nesterov momentum 0.99, weight decay $3{\times}10^{-5}$), or AdamW \citep{loshchilov2019adamw} as used by \citet{cerri2026fomo} (LR $10^{-4}$ and weight decay $3{\times}10^{-5}$). (ii) \emph{Skip connections during pretraining}: plain U-Net skips; mask-token skips, in which the features passed through each skip connection are replaced, at masked positions, by a learned token for that level \citep{tian2023spark}; or no skips. The two plain-skip configurations were repeated with a second random seed for pretraining. 

\subsection{Downstream tasks}
\label{sec:downstream}

Downstream experiments presented in the main paper compare the AdamW and SGD plain-skip models on three segmentation and three classification tasks. We also include from-scratch runs and fine-tuned nnFoundation$_\text{CNN}$ runs as reference points. Preprocessing and full recipes are given in the appendix (\sectionref{sec:app-downstream}).

\paragraph{Segmentation} We followed the low-data protocol of nnFoundation on three tasks: glioma (BraTS-GLI 2024 \citep{deverdier2024bratsgli,karargyris2023medperf}; 20 training and 809 test cases), meningioma (BraTS-MEN \citep{labella2023bratsmen}; 20 train, 500 test) and multiple sclerosis (MS) lesions (MSLesSeg \citep{guarnera2025mslesseg}; 10 train, 47 test). The training and test splits had no patient overlap. The decoder was initialised randomly, and the network was trained for 300 epochs with one of two recipes: SGD with LR $10^{-3}$ and weight decay of $3{\times}10^{-5}$, or AdamW with LR $10^{-4}$ and weight decay of $5{\times}10^{-2}$, following the fine-tuning recipes of nnFoundation. 

We report the mean Dice score at the final checkpoint over all test cases with a tumour or lesion (whole-tumour Dice for glioma and meningioma). All fine-tunes were repeated once with a second randomly sampled training set that shares no patient with the first (\figureref{fig:seg-draw2}). To compare the two fine-tuning recipes for a given pretraining optimiser, we paired the AdamW and SGD fine-tunes of each pretrained model on each task and training set (four pairs per task), and compared their difference in mean Dice with the differences between runs of the same recipe (\sectionref{sec:app-recipes}).

\paragraph{Classification} We tested three binary tasks on T1w images: glioma type (BraTS-GLI; 208 training and 259 test subjects), meningioma grade (BraTS-MEN \citep{labella2024meningiomadata}; 320 training and 398 test subjects) and Alzheimer's disease (AD) against cognitively normal (CN) (BrainLat, \citealp{prado2023brainlat}; 164 training and 199 test subjects). Following the nnFoundation classification recipe, a linear head was placed on the globally pooled stage-5 output and the whole network was fine-tuned with AdamW (LR $3{\times}10^{-4}$, weight decay $10^{-2}$) for 5,000 steps, with three random seeds per model. We report the test area under the receiver operating characteristic curve (AUROC) at the checkpoint with the best validation AUROC.

To separate the scale of the deep stages from their pretrained content, we also fine-tuned two modified encoders. In the \emph{redrawn} encoder, the convolution weights of stages 4 and 5 were replaced by random weights of the same scale (standard Gaussian sampling, then rescaled by Frobenius norm). In the \emph{AdamW-scale} encoder, stages 4 and 5 of an SGD-pretrained encoder (or of nnFoundation$_\text{CNN}$) were replaced by those of the redrawn AdamW-pretrained encoder (\sectionref{sec:app-downstream}).

Finally, we report linear probes on the frozen encoders. A logistic regression was fitted on the features of the training subjects and scored on the same test subjects as the fine-tunes, for two feature sets: (i) the globally pooled output of stage 5, as used by the fine-tuning head, and (ii) the outputs of stages 1--3, each averaged within the eight octants of the volume and concatenated, as in the released nnFoundation code. Further details are given in \sectionref{sec:app-downstream}.

\section{Results}
\label{sec:results}

\subsection{Pretraining: effect of optimiser \& skip connections}

\tableref{tab:pretrain} reports diagnostic metrics for MAEs pretrained with different settings, i.e., varying the optimiser recipe (SGD or AdamW) and the type of skip connections between the encoder and decoder during pretraining. SGD with plain skip connections is the only setting which resulted in no learned structure in the convolutional layers of the deepest stage of the encoder, i.e., the structure index was equal to 1.0, similar to a random matrix. 

Although AdamW pretraining with plain skips did yield learned structure in the deep weights, the output of stage 5 was still not important to the masked-reconstruction objective -- the loss increased by a mere 0.4\% when the output of stage 5 was replaced by zeros, i.e., the decoder bypassed the stage. The rise in reconstruction loss was higher for models with mask-token skips and particularly for models with no skips. However, in SGD pretraining with no skips, the reconstruction loss increased by only 5.2\% when the convolutions in stage 5 were `switched off', i.e., the average pooled shortcut from stage 4 was passed through to the decoder, suggesting that stage-5 weights remain unimportant even when trained.

\figureref{fig:scale} presents the same scale and structure diagnostic metrics across all encoder stages, as well as the scale of the InstanceNorm gains over the course of pretraining. Interestingly, the scale of convolutional weights in stages 4 and 5 decreased by an order of magnitude for all SGD pretraining approaches, even with no skip connections between the encoder and decoder during pretraining. Conversely, the weight scale increased in deep stages for AdamW pretraining. The structure index increased for deeper stages across all pretraining recipes with the exception of stage 5 in SGD pretraining with plain skips, where the convolutional weights remain untrained, with a structure index of 1.0.
\figureref{fig:scale}c shows that, similar to the convolutional weights, the scale of the InstanceNorm gains decreases over the course of SGD pretraining with plain skips. Indeed, the scale of the stage-5 gains followed exactly the trajectory expected if only weight decay was applied to them, with no movement due to gradient updates, while the stage-4 gains follow this trajectory for the first 150,000 steps before diverging. The gains for the AdamW-pretrained models remain at approximately constant scale throughout pretraining.

We observed similar behaviour in fine-tuning experiments in the next section, whereby AdamW training moved weights much more than SGD training. Whereas SGD updates are directly proportional to the gradient size, AdamW normalises the step by the second moment of the gradients, so that even weights with weak gradients are updated. Further explanation of the behaviour under these two optimisers can be found in the appendix (\sectionref{sec:app-updates}).

\begin{table}[!htb]
\floatconts
  {tab:pretrain}
  {\caption{Diagnostic metrics (\sectionref{sec:diagnostics}) for stage 5 after MAE pretraining, by optimiser and type of skip connection. \textbf{Scale}: weight scale relative to initialisation. \textbf{Structure}: median structure index ($>1$ implies learned structure). \textbf{Residual off} and \textbf{Zeroed}: rise in reconstruction loss under two ablations, with 95\% bootstrap CIs.}}
  {\begin{tabular}{@{}llcccc@{}}
  \toprule
  Optimiser & Decoder skips & Scale & Structure & Residual off (\%) & Zeroed (\%) \\
  \midrule
   & Plain & 0.019 & 1.0 & 0.0 [0.0, 0.0] & 0.0 [0.0, 0.0] \\
  SGD & Mask-token & 0.081 & 2.6 & 0.84 [0.77, 0.91] & 3.1 [2.9, 3.3] \\
   & None & 0.057 & 4.3 & 5.2 [5.1, 5.4] & 300 [286, 314] \\
  \midrule
   & Plain & 4.3 & 3.4 & 0.43 [0.40, 0.46] & 0.40 [0.36, 0.43] \\
  AdamW & Mask-token & 4.7 & 3.0 & 1.19 [1.11, 1.27] & 6.2 [5.9, 6.6] \\
   & None & 4.8 & 4.0 & 10.5 [10.0, 10.9] & 312 [298, 326] \\
  \bottomrule
  \end{tabular}}
\end{table}

\begin{figure}[!htb]
\floatconts
  {fig:scale}
  {\caption{
  Per-stage (a) weight scale and (b) structure index after pretraining. (c) Mean InstanceNorm gain of stages 4 and 5 during pretraining with plain skips. The grey band shows the trajectory expected under weight decay alone.  
  }}
  {\includegraphics[width=\linewidth]{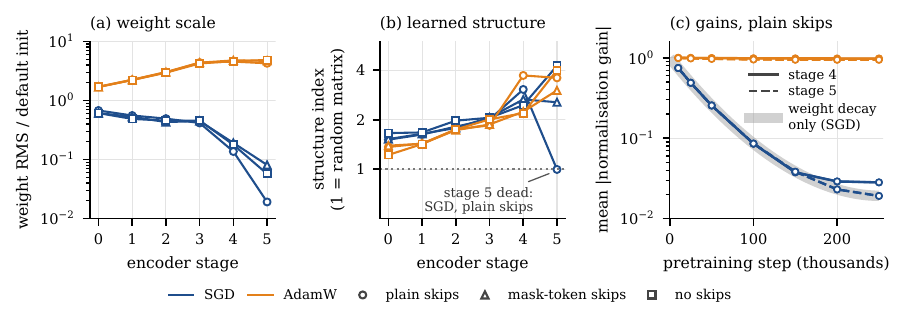}}
\end{figure}

\subsection{Fine-tuning: downstream segmentation and classification}
\label{sec:res-finetuning}

Learning structure does not in itself indicate that the AdamW-pretrained model with plain skips is superior to the SGD-pretrained models for downstream tasks. Therefore, we explore the impact on fine-tuning for three segmentation and three classification tasks. Results for the other pretrained models (mask-token skips and no skip connections) can be found in \sectionref{sec:app-altdecoders}.

\paragraph{Weight movement after fine-tuning}\label{sec:res-finetuning_motion} We first study the effect of optimiser on movement of deep weights during fine-tuning (\tableref{tab:motion}). Given the relatively larger scale of AdamW-pretrained deep weights, SGD fine-tuning moves them very little. By contrast, the larger weight update steps under AdamW led to the small SGD-pretrained weights being overwritten. AdamW fine-tuning of AdamW-pretrained models and SGD fine-tuning of SGD-pretrained models yielded seemingly reasonable weight updates, where the weights were moved but generally not completely overwritten. The results are reported for AdamW segmentation fine-tuning runs with peak LR $10^{-4}$; with LR $10^{-3}$, AdamW fine-tuning led to larger changes in AdamW-pretrained weights (46--78$^\circ$ rotation across stages 3--5). 

\begin{table}[!t]
\floatconts
  {tab:motion}
  {\caption{Rotation of the convolution weights of each encoder stage after fine-tuning. \textbf{Scale before}: weight scale relative to initialisation before fine-tuning (range over layers). \textbf{Rotation}: angle between each weight tensor before and after fine-tuning (range over layers, pretraining seeds and tasks). Bold: every layer retained ($<2^\circ$) or largely overwritten ($\geq 55^\circ$).}}
  {\begin{tabular}{@{}lccccc@{}}
  \toprule
  & & & \multicolumn{3}{c}{Rotation ($^\circ$) during fine-tuning} \\
  \cmidrule(l){4-6}
  Pretraining & & Scale & Segmentation, & Segmentation, & Classification, \\
  optimiser & Stage & before & SGD & AdamW & AdamW \\
  \midrule
   & 3 & 3.12--4.42 & \textbf{0.5--1.2} & 21--29 & 3--22 \\
  AdamW & 4 & 4.32--4.84 & \textbf{0.0--0.1} & 12--29 & 3--20 \\
   & 5 & 3.90--4.60 & \textbf{0.00--0.03} & 13--33 & 4--26 \\
  \midrule
   & 3 & 0.31--0.49 & 10--28 & \textbf{63--79} & 33--79 \\
  SGD & 4 & 0.11--0.24 & 17--51 & \textbf{77--87} & \textbf{58--87} \\
   & 5 & 0.02 & 34--76 & \textbf{87--89} & \textbf{88--90} \\
  \midrule
  \multirow{3}{*}{\shortstack[l]{nnFoundation\\(SGD)}} & 3 & 0.35--0.44 & 13--35 & \textbf{72--80} & \textbf{58--80} \\
   & 4 & 0.003--0.076 & 5--74 & \textbf{86--98} & \textbf{84--98} \\
   & 5 & $8.1{\times}10^{-5}$ & \textbf{$\le$0.002} & \textbf{90} & \textbf{90} \\
  \bottomrule
  \end{tabular}}
\end{table}

\begin{figure}[!t]
\floatconts
  {fig:seg}
  {\caption{Segmentation Dice after full fine-tuning, by pretraining optimiser (colour) and fine-tuning recipe (x-axis) for the models pretrained with plain skips.}}
  {\includegraphics[width=\linewidth]{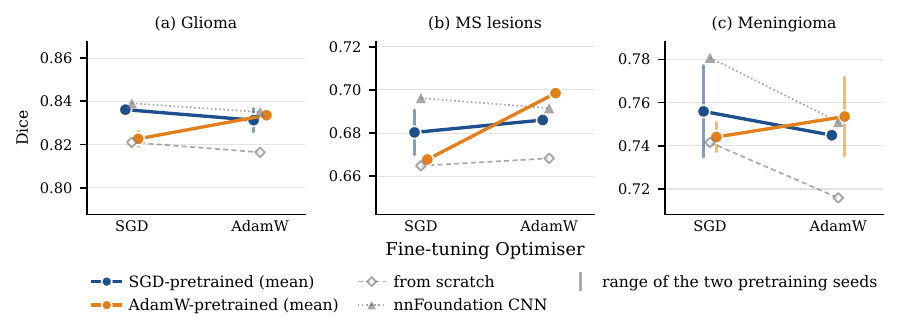}}
\end{figure}

nnFoundation$_\text{CNN}$ presents an exception to the above observation that SGD fine-tuning updates SGD-pretrained weights -- its stage-5 weights did not train during fine-tuning. The outputs of its stage-5 convolutions have a variance far below the constant $\epsilon$ of the \mbox{InstanceNorm} layers that follow them, so both the convolution weights and the Instance\-Norm gains receive vanishingly small gradients (see \sectionref{sec:app-instancenorm} for more details).

\begin{table}[!t]
\floatconts
  {tab:cls-probe-main}
  {\caption{Linear probes on frozen encoders (test AUROC) for the plain-skip models, a randomly initialised encoder and nnFoundation$_\text{CNN}$. Values for the pretrained plain-skip models are means over the two pretraining seeds. \emph{Mean}: unweighted mean over the three tasks. The full linear probe protocol and the results for the other models are in the appendix (\tableref{tab:cls-probe}).}}
  {\setlength{\tabcolsep}{4pt}%
  \begin{tabular}{@{}lcc@{\hspace{12pt}}cc@{\hspace{12pt}}cc@{\hspace{12pt}}cc@{}}
  \toprule
  & \multicolumn{2}{c}{Glioma type} & \multicolumn{2}{c}{Mening. grade} & \multicolumn{2}{c}{AD vs CN} & \multicolumn{2}{c}{Mean} \\
  \cmidrule(lr){2-3}\cmidrule(lr){4-5}\cmidrule(lr){6-7}\cmidrule(lr){8-9}
  & Stages & Stage & Stages & Stage & Stages & Stage & Stages & Stage \\
  Frozen encoder & 1--3 & 5 & 1--3 & 5 & 1--3 & 5 & 1--3 & 5 \\
  \midrule
  Random initialisation & 0.776 & 0.714 & 0.717 & 0.575 & 0.614 & 0.503 & 0.702 & 0.597 \\
  AdamW-pretrained & 0.817 & 0.801 & \textbf{0.791} & 0.758 & 0.582 & 0.596 & 0.730 & 0.718 \\
  SGD-pretrained & \textbf{0.822} & 0.806 & 0.777 & 0.703 & 0.596 & 0.596 & 0.732 & 0.702 \\
  nnFoundation$_\text{CNN}$ & 0.816 & 0.680 & 0.772 & 0.614 & \textbf{0.659} & 0.476 & \textbf{0.749} & 0.590 \\
  \bottomrule
  \end{tabular}}
\end{table}

\begin{figure}[!t]
\floatconts
  {fig:cls}
  {\caption{Classification AUROC after full fine-tuning: (a) glioma type, (b) meningioma grade, (c) AD vs CN. Small markers show single fine-tunes (three seeds per pretrained model), bars their range and circles their mean.}}
  {\includegraphics[width=\linewidth]{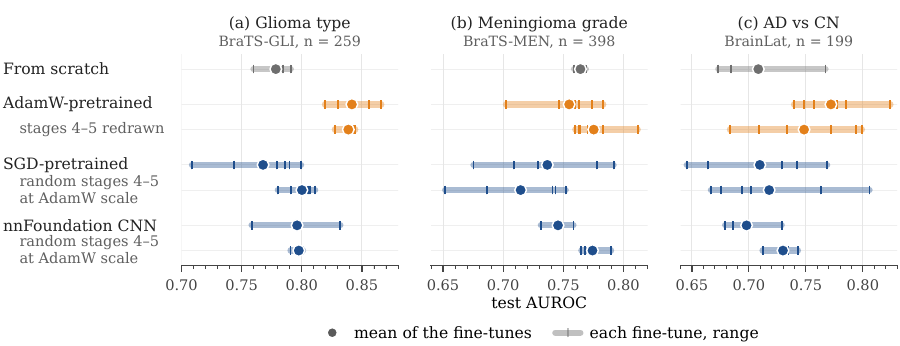}}
\end{figure}

\paragraph{Segmentation performance}\label{sec:res-finetuning_seg} \figureref{fig:seg} presents the Dice scores for three downstream tasks, comparing the pretraining and fine-tuning optimiser recipes. For AdamW-pretrained models, AdamW fine-tuning gave a higher Dice than the SGD recipe on glioma segmentation in all four pairs of runs (two pretraining seeds and two fine-tuning sets, \figureref{fig:seg} and \figureref{fig:seg-draw2}; $+0.009$ to $+0.028$). On MS lesions, the difference was positive in all four pairs but exceeded the same-recipe differences in only two (\sectionref{sec:app-recipes}). On meningioma, AdamW fine-tuning missed more tumours entirely (45--67 of 500, against 39--42), but segmented the tumours detected by both runs better ($+0.005$ to $+0.040$). For SGD-pretrained models, we observed no consistent difference between the two fine-tuning recipes.

Finally, fine-tuning the pretrained models here yielded some modest gains over training from scratch, though nnFoundation$_\text{CNN}$ run with SGD fine-tuning generally achieved the highest, or close to the highest, performance for each of the three tasks. However, the goal of this work was not to achieve state-of-the-art segmentation performance, but rather to understand the causes and effects of dead deep stages in MAE-pretrained 3D U-Nets. In particular, in order to run a wide range of controlled experiments, we used a pretraining schedule of 250,000 steps on 66,357 volumes, following OpenMind, rather than the 625,000 steps of the more recent nnFoundation work, which trained on over 2.1 million volumes.

\paragraph{Classification performance}\label{sec:res-finetuning_class} \figureref{fig:cls} presents the performance of the pretrained models when fine-tuned for three different classification tasks. We observed higher average AUROC for AdamW-pretrained models compared to SGD-pretrained models. However, most ranges across fine-tune seeds overlap, with the exception of glioma type classification where all six AdamW-pretrained runs outperform all six SGD-pretrained runs (mean AUROC 0.842 vs 0.768). Replacing the pretrained stages 4 and 5 with random weights does not lead to any consistent degradation in classification performance across classification tasks. Therefore, the experiments provide no evidence that the pretrained content of those deep stages contributes to classification performance here, even if there is learned structure after pretraining. Given the low number of observations, statistical tests would not have sufficient power here. Therefore, we treat these results as indicative, and do not draw final conclusions -- further experiments with more seeds, more classification tasks, and more pretrained models would be required to confirm these findings. 

\tableref{tab:cls-probe-main} reports linear probes on the frozen encoders. For nnFoundation$_\text{CNN}$, a probe on the dead stage 5 was no better than a probe on a randomly initialised encoder (mean AUROC 0.590 against 0.597), whereas a probe on stages 1--3 of the same encoder reached 0.749. The exact cause of this difference is yet to be determined. On one hand, a noticeable improvement was also observed between probes on early stages and the deepest stage of the randomly initialised encoder (0.702 against 0.597), which supports the idea that poor deep stages can degrade the information extracted by earlier stages. On the other hand, the gap between early stages and the deepest stage was smaller for our SGD-pretrained models (0.732 against 0.702) which also contained a dead stage 5, suggesting that a single dead stage does not fully explain the difference. For glioma type and meningioma grade, probes on stages 1--3 (0.816--0.822 and 0.772--0.791) mostly matched or exceeded full fine-tuning of the same encoders. Overall, fine-tuning was clearly better only for AD vs CN, where our plain-skip pretrained models reached 0.710 and 0.772 after fine-tuning against 0.582--0.596 with the probe.

\section{Discussion and limitations}
\label{sec:discussion}

With plain skip connections, the decoder can restore masked blocks from the shallow, high-resolution features, so the deepest stage receives very little gradient (\sectionref{sec:app-gradients}). Under SGD, whose steps are proportional to the gradient, weight decay then dominates and the stage shrinks without training. AdamW rescales weak gradients and so trains the stage, but the objective still does not require the stage, since removing the stage-5 output raised the masked reconstruction loss by only 0.4\% (\tableref{tab:pretrain}). Even without skip connections, where all information must pass through stage 5, switching off its convolutions increased the loss by at most 10.5\%, because most of the information passed through the pooled shortcut. Changing the optimiser therefore may avoid the `dead' stage that occurs with SGD, but the stage is simply bypassed instead.

This may help to explain why we found no clear evidence that a dead deepest stage hinders downstream tasks -- these tasks may simply not require this stage. Earlier studies reported downstream gains from removing skip connections during reconstruction pretraining \citep{zhang2023dive,zhou2023pcrlv2}, but in our experiments neither mask-token skips nor the absence of skips improved segmentation or classification consistently (\tableref{tab:alt-seg} and \tableref{tab:alt-cls}), and stages 4 and 5 of an AdamW-pretrained encoder could be replaced with random weights at no consistent cost in classification (\figureref{fig:cls}). We found no evidence that fine-tuning relies on what the deepest stages learn during MAE pretraining. The benefit of pretraining appears to lie in the earlier stages, which is also where frozen features were most useful. For nnFoundation$_\text{CNN}$, linear probes on stage 5 were no better than probes on a randomly initialised encoder, whereas probes on stages 1--3 were among the best of all models (\tableref{tab:cls-probe-main}).

The scale of the pretrained weights does not, in itself, influence the output of a forward pass, given that every convolution is followed by a normalisation layer. However, the starting scale of the weights determines how far a given fine-tuning recipe moves the weights (\tableref{tab:motion}). An AdamW fine-tuning recipe reasonably adapted AdamW-pretrained weights and completely overwrote small SGD-pretrained weights, while SGD fine-tuning left AdamW-pretrained deep stages almost unchanged. For AdamW-pretrained models, the AdamW recipe gave a consistently higher Dice on glioma segmentation, while the results for MS lesions and meningioma were less clear, and would require more runs to draw conclusions.

In practice, we recommend checking a pretrained encoder for dead stages before use, taking frozen features from earlier stages when one is found, and considering the pretrained weight scale when choosing a fine-tuning recipe. For future pretraining, developers should check that the deepest stage is learning and, if it is not, consider dropping it (stage 5 holds 37\% of the parameters of the ResEnc-L encoder) or adding a global pretraining objective to engage it.

\paragraph{Limitations} Our controlled experiments were restricted to one architecture (ResEnc-L), brain MRI and a 250,000-step schedule. The survey indicates that the dead stage is not specific to this setting, as it appears in public checkpoints pretrained by others on different data and with schedules of up to 625,000 steps. We compared the SGD and AdamW recipes as they are used in practice, so they differ in learning rate and schedule as well as in the optimiser. The downstream differences in performance were small relative to the variation between runs, so we draw conclusions only from effects that were consistent across tasks, seeds and training sets. Pretraining objectives that engage the deepest stages, and tasks that require them, remain to be tested.

\clearpage

\acks{This work was supported by the European Research Council (ERC) Consolidator Grant AI-NEXT (project ID: 101171462). PV is partially funded by an Else Kröner Clinician Scientist Endowed Professorship from the Else Kröner Fresenius Foundation (reference number: 2022\_EKCS.17). AdR is supported by the Bonfor Startup Postdoc Fellowship (reference number: 2024-1B-10). Data used in this publication were obtained as part of the Brain Tumor Segmentation (BraTS) Challenge project through Synapse ID: syn53708249, syn51156910.}

\bibliography{references}

\clearpage
\appendix

\section{Implementation details}
\label{sec:app-methods}

\subsection{Survey of publicly released models}

We collected 50 publicly released checkpoints of 3D medical foundation models (\tableref{tab:survey}): 19 CNNs of the nnU-Net family pretrained with nnU-Net's SGD recipe, and 31 models pretrained with other recipes (CNNs and Swin transformers trained with Adam or AdamW, ViTs, and CNNs trained with other SGD recipes). For every checkpoint we computed the diagnostic metrics below for each encoder stage; for ViTs, we treated each quarter of the transformer blocks as a stage. 

\begin{table}[!htb]
\floatconts
  {tab:survey-dead}
  {\caption{The six public foundation models with a dead deepest stage. All six are nnU-Net-family CNNs pretrained as in \tableref{tab:survey}'s first group: SGD with Nesterov momentum 0.99, coupled weight decay $3{\times}10^{-5}$ and peak LR $10^{-2}$ (except where marked), with plain decoder skips; the dead stage is stage 5 in each. Scale: median convolution-weight RMS of stage 5 over default-initialisation RMS. Change on zeroing: relative change of the stage's output when its convolutions are zeroed.}}
  {\setlength{\tabcolsep}{4pt}%
  \begin{tabular}{@{}llrr@{}}
  \toprule
  Model & Objective & Scale & Change on zeroing \\
  \midrule
  nnFoundation CNN & MAE & $8.1{\times}10^{-5}$ & $4.6{\times}10^{-9}$\% \\
  nnFoundation CNN, large & MAE & $1.2{\times}10^{-4}$ & 0\% \\
  SSL3D-challenge MAE (Pep3Crew) & MAE, auxiliary heads & $1.3{\times}10^{-5}$ & $3.0{\times}10^{-13}$\% \\
  OpenMind MAE & MAE & 0.047 & 0.033\% \\
  MissingPiece MAE & MAE & $3.3{\times}10^{-7}$ & 0\% \\
  OpenMind VolumeFusion & VolumeFusion & 1.7$^\ast$ & 3.5\% \\
  \bottomrule
  \end{tabular}\par\smallskip
  \parbox{\linewidth}{\raggedright $^\ast$Pretrained at a peak LR of $10^{-3}$ rather than $10^{-2}$, so coupled weight decay shrank the stage only to $0.67{\times}$ its He initialisation ($1.7{\times}$ the default PyTorch initialisation).\\[2pt]
  Sources: nnFoundation \citep{ulrich2026nnfoundation}; OpenMind \citep{wald2024openmind}; MissingPiece \citep{eckstein2025missing}; SSL3D-challenge MAE (Pep3Crew) \citep{gordaliza2026brainfm} and its released checkpoint (\url{https://huggingface.co/MIC-DKFZ/SSL3D-checkpoints}).}}
\end{table}

{\setlength{\tabcolsep}{4pt}\setlength{\LTcapwidth}{\linewidth}%
\begin{longtable}{@{}>{\raggedright\arraybackslash}p{4.3cm}rr>{\raggedright\arraybackslash}p{8.4cm}@{}}
\caption{The 50 surveyed public 3D medical foundation models by pretraining recipe, with the number whose deepest encoder stage is dead (models in bold; details in \tableref{tab:survey-dead}). \emph{Dead}: the stage carries only the weight-decay signature (one common convolution-weight scale and channel-identical InstanceNorm gains), confirmed functionally (zeroing the stage's convolutions changes its output by at most 3.5\% in every dead stage, against at least 28\% in every trained deepest stage measured). Tested on every encoder stage of every checkpoint, the signature appears in these six deepest stages only. nnU-Net SGD recipe: Nesterov momentum 0.99, polynomial decay, coupled weight decay on every parameter.}\label{tab:survey}\\
\toprule
Pretraining recipe & $n$ & Dead & Models \\
\midrule
\endfirsthead
\multicolumn{4}{@{}l}{\tablename~\thetable{} (continued)}\\
\toprule
Pretraining recipe & $n$ & Dead & Models \\
\midrule
\endhead
\bottomrule
\endfoot
  \multicolumn{4}{@{}l}{\textit{nnU-Net-family CNNs, nnU-Net SGD recipe (19 checkpoints)}} \\
  MAE, plain skips & 5 & \textbf{5} & \textbf{nnFoundation CNN; nnFoundation CNN, large; OpenMind MAE; SSL3D-challenge MAE (Pep3Crew); MissingPiece MAE} \\
  Dense pretext (VolumeFusion), plain skips & 1 & \textbf{1} & \textbf{OpenMind VolumeFusion} \\
  Image restoration (Models Genesis objective), plain skips & 2 & 0 & OpenMind Models Genesis; MissingPiece Models Genesis \\
  Sparse MAE (S3D, SparK-style), mask-token skips & 2 & 0 & OpenMind S3D; MissingPiece S3D \\
  Contrastive or inpainting; no skips, or a head on pooled features of all stages & 4 & 0 & OpenMind SwinUNETR-SSL; OpenMind VoCo; MissingPiece VoCo; OpenMind SimCLR \\
  Supervised segmentation pretraining, skips and deep supervision & 2 & 0 & STU-Net-B; MissingPiece MultiTalent \\
  Two-stage pretraining (second stage from a pretrained encoder), plain skips & 3 & 0 & SSL3D: NTUST VoCo + MAE; SSL3D: HiLab Vox-MSD; SSL3D: The Latent Campus \\
  \addlinespace
  \multicolumn{4}{@{}l}{\textit{Other recipes (31 checkpoints)}} \\
  CNN or Swin, Adam(W); no plain-skip MAE among them & 14 & 0 & AMAES ResEnc-B, FOMO300K; Brain-ID; BrainMVP; 3D-Neuro-SimCLR; BrainSegFounder, BraTS; SuPreM U-Net; SuPreM SegResNet; Swin UNETR SSL; VoCo-B; VoComni-B; CT-FM; SSL3D: Isikun VCL; SSL3D: PVG BigSimCLR-3D; FOMO25: Pep3Crew UNet-VAE \\
  ViTs (block quarters as stages) & 14 & 0 & nnFoundation ViT (Primus-L); nnFoundation ViT, small; OpenMind Primus-M MAE; OpenMind Primus-M SimMIM; OpenMind Primus-M SimCLR; OpenMind Primus-M VoCo; SSL3D: Isikun Primus-M VCL; SSL3D: NTUST Primus-M MAE-filtered; SSL3D: The Latent Campus Primus-M; SSL3D: gamma Primus-M DINOv2; BrainIAC; BM-MAE; neuroVFM; SAM-Med3D-turbo \\
  CNN, SGD, no skips or no weight decay & 3 & 0 & Models Genesis, chest CT; MedicalNet ResNet-50; MedicalNet ResNet-18 \\
  \midrule
  Total & 50 & 6 & \\
\end{longtable}}

{\noindent Sources for \tableref{tab:survey}: nnFoundation \citep{ulrich2026nnfoundation}; OpenMind \citep{wald2024openmind}; MissingPiece \citep{eckstein2025missing}; SSL3D-challenge MAE (Pep3Crew) \citep{gordaliza2026brainfm}; SSL3D-challenge checkpoints\footnote{\url{https://huggingface.co/MIC-DKFZ/SSL3D-checkpoints}}, with method papers for HiLab \citep{zhou2026voxmmsd}, Isikun \citep{yavuz2024vcl} and The Latent Campus \citep{vaish2025cva}; STU-Net-B \citep{huang2023stunet}; AMAES ResEnc-B \citep{munk2024amaes,cerri2026fomo}; Brain-ID \citep{liu2024brainid}; BrainMVP \citep{rui2025brainmvp}; 3D-Neuro-SimCLR \citep{kaczmarek2025simclr}; BrainSegFounder \citep{cox2024brainsegfounder}; SuPreM \citep{li2024suprem}; Swin UNETR SSL \citep{tang2022self}; VoCo-B \citep{wu2024voco,wu2026voco}; VoComni-B \citep{wu2026voco}; CT-FM \citep{pai2025ctfm}; FOMO25 UNet-VAE \citep{munk2026fomo25,gordaliza2026brainfm}; BrainIAC \citep{tak2026brainiac}; BM-MAE \citep{robinet2025bmmae}; neuroVFM \citep{kondepudi2026neurovfm}; SAM-Med3D-turbo \citep{wang2025sammed3d}; Models Genesis \citep{zhou2021models}; MedicalNet \citep{chen2019med3d}.\par}

\subsection{Diagnostic metrics}
\label{ref:app-diagnostics}

\paragraph{Weight scale} For each convolutional weight tensor we computed the root mean square (RMS) of its entries, divided by the RMS expected under PyTorch's default initialisation, $1/\sqrt{3\,C_\text{in}k^3}$, where $C_\text{in}$ is the number of input channels and $k$ the kernel size. A value of 1 means that the tensor is as large as at initialisation. We report the median over all convolutions of a stage. We also report the mean absolute gain across InstanceNorm layers.

\paragraph{Structure index} To test whether a convolution's weights contain learned structure, we compare its largest singular value to the expected baseline for a random matrix of the same size and scale. First, we reshape the convolution weight tensor into a matrix $W$ of size $C_\text{out} \times C_\text{in}k^3$, where $C_\text{out}$ is the number of output channels. For a large matrix with independent, identically distributed zero-mean entries with finite fourth moment, the singular values approximately follow the Marchenko--Pastur law, and the largest lies close to the upper edge of its support, $\text{RMS}(W)\,(\sqrt{C_\text{out}} + \sqrt{C_\text{in}k^3})$. We define the structure index as the ratio of the largest singular value of $W$, $\sigma_\text{max}(W)$, to this edge,
\begin{equation}
S(W) = \frac{\sigma_\text{max}(W)}{\text{RMS}(W)\,\big(\sqrt{C_\text{out}} + \sqrt{C_\text{in}k^3}\big)}.
\end{equation}
This is the inverse square root of the Marchenko--Pastur soft rank of \citet{martin2021implicit}, with the noise level given by the RMS of the weights. Per stage, we report the median of $S$ over the stage's convolutions. By construction, a random matrix gives $S \approx 1$, whereas if training leads the weights to amplify some input pattern beyond what a random matrix can produce, this gives a singular value above the edge, so $S > 1$. The converse does not hold: learned structure that is weak or spread evenly across directions may leave $S$ close to 1, so we do not take $S \approx 1$ on its own as evidence that a stage is untrained, and also take the weight scale into account.

\paragraph{Dead stage} Under SGD with coupled weight decay, a parameter that receives no gradient from the loss simply decays over the course of training. In the end, the resulting parameter is the starting parameter multiplied by $\exp\!\big(-\tfrac{\lambda}{1-\mu}\sum_t \eta_t\big)$, where $\eta_t$ is the learning rate (LR) at step $t$, $\mu$ is the momentum factor, and $\lambda$ is the weight decay rate. For the SGD recipe used here this factor is 0.019. We call a stage \emph{dead} when it carries only this weight-decay signature: its convolutional weights share one common scale, and its InstanceNorm gains are identical across channels and have shrunk by the same factor as the weights. Concretely, we compare each tensor's RMS with its RMS at initialisation (PyTorch's default or He initialisation for convolution weights). A stage is \textit{dead} if (i) all convolutions in the stage have shrunk by the same factor, to within a factor of 1.2; (ii) every InstanceNorm layer has channel-identical gains (coefficient of variation below $10^{-2}$), excluding gains initialised at zero; (iii) the gains have shrunk by the same factor as the convolutional weights, again to within a factor of 1.2; and (iv) the gains have shrunk by at least 5\%, which excludes a stage saved at initialisation. In our own pretraining runs, such a stage also had a structure index of 1.0. For the surveyed models, we confirmed each dead stage functionally by setting its convolutions to zero and measuring the relative change in its output on three T1w volumes.

\paragraph{Deepest-stage ablations} To measure how much the pretraining objective relies on the deepest stage (stage 5), we report the relative rise in masked-reconstruction loss under two conditions. \textit{Residual off}: the output of each stage-5 residual block is replaced by zeros before the residual connection adds it to the block's input, so that the output of stage 5 is simply the unchanged shortcut, i.e., the average-pooled stage-4 output. \textit{Zeroed}: the final output of stage 5 is replaced by zeros, so that the decoder receives nothing from this stage. The first condition removes only what the stage-5 convolutions contribute; the second removes everything that passes through stage 5. Both were computed on 200 held-out volumes with two fixed masks each. Confidence intervals (95\%) are percentile intervals from 2,000 bootstrap resamples of the volumes.

\paragraph{Weight movement during fine-tuning} For each convolutional tensor, we report its scale after fine-tuning and its rotation, i.e., the angle between the flattened tensor before and after fine-tuning. A constant scaling of the convolutional weights will generally not have an effect on a forward pass, as the convolutional layers are followed by InstanceNorm layers; therefore, rotation is a better measure of how much the layer effectively changes. An angle near 0$^\circ$ means that the pretrained weights are retained. An angle near 90$^\circ$ means that the pretrained weights have been overwritten.

\subsection{Pretraining runs}

All pretraining runs trained the ResEnc-L U-Net of nnU-Net as a masked autoencoder within the nnssl framework \citep{wald2024openmind}: 75\% of $16^3$-voxel blocks were masked, and the mean squared error was computed on the masked voxels. Following the OpenMind schedule, each run trained for 250,000 steps with a batch size of 8 on $160^3$-voxel patches at 1\,mm isotropic spacing, using 66,357 volumes of the OpenMind dataset (39,532 T1w, 21,503 T2w and 5,322 FLAIR volumes from 31,457 subjects), resampled to 1\,mm where necessary and z-scored over the head; 200 further volumes were held out for the ablation.

We varied two factors. (i) \emph{Optimiser}: \emph{SGD}, as used by OpenMind and nnFoundation \citep{wald2024openmind,ulrich2026nnfoundation} (peak LR $10^{-2}$ with polynomial decay, Nesterov momentum 0.99, coupled weight decay $3{\times}10^{-5}$ applied to every parameter), or \emph{AdamW}, following \citet{cerri2026fomo}, (LR $10^{-4}$ with 1,000 warm-up steps and cosine decay, $\beta = (0.9, 0.98)$, decoupled weight decay $3{\times}10^{-5}$). (ii) \emph{Skip connections between encoder and decoder during pretraining}: \emph{plain} U-Net skips; \emph{no skips}, where skip connections are removed entirely during pretraining and the decoder sees only the stage-5 output; or \emph{mask-token} skips, in which the features passed through each skip connection are replaced, at masked positions, by a learned token for that level, while the stage-5 output reaches the decoder unchanged \citep{tian2023spark}. In contrast to \citet{wald2025revisiting}, we retain a dense encoder, i.e., no sparse convolutions, so that the only change against our other configurations is the skip connection of masked positions. This gives six configurations. The two plain-skip pretraining configurations were repeated with a second random seed.

To examine the effect of patch size and voxel spacing, we ran shortened versions of the SGD plain-skip configuration (25,000 steps on 4,000 T1w volumes) with patches of $64^3$, $128^3$, $192^3$ and $256^3$ voxels, at 1\,mm spacing and at 0.5\,mm spacing (the same volumes upsampled by a factor of two). Weight decay was raised to $7.4\times 10^{-4}$ so that the effect of the accelerated decay could be seen after only 25,000 steps.

\subsection{Downstream tasks}
\label{sec:app-downstream}

We include downstream experiments on the plain-skip models (two pretraining seeds per optimiser) in the main text, alongside results from models trained from scratch or fine-tuned from nnFoundation$_\text{CNN}$ as references. Supplementary results on the mask-token and no-skip models are in \sectionref{sec:app-altdecoders}. 

\subsubsection{Segmentation}

\paragraph{Datasets} We followed the low-data protocol of nnFoundation: glioma segmentation on BraTS-GLI 2024 \citep{deverdier2024bratsgli,karargyris2023medperf} (20 training cases, 809 test cases with tumour), meningioma segmentation on BraTS-MEN \citep{labella2023bratsmen} (20 training cases, 500 test cases) and multiple sclerosis lesion segmentation on MSLesSeg \citep{guarnera2025mslesseg} (10 training cases, 47 test cases). The test cases were used for final evaluation only, and shared no patients with the training sets. 

\paragraph{Preprocessing} All three tasks used the nnU-Net pipeline \citep{isensee2021nnunet} at 1\,mm isotropic spacing, with each contrast z-scored over the non-zero voxels. The input for glioma and meningioma segmentation had four contrasts in four input channels (T1w, contrast-enhanced T1w, T2w and FLAIR) and MS lesion segmentation had three input contrasts (FLAIR, T1w and T2w). Since the encoders were pretrained on single-contrast inputs, the weights of the first convolution were repeated over the input contrasts and divided by the number of input channels; these weights were then fine-tuned.

\paragraph{Fine-tuning recipes} The pretrained encoder was transferred and the decoder was initialised randomly. All models were trained with $192^3$-voxel patches and a batch size of 2 for 300 epochs of 250 steps, without deep supervision, and evaluated at the final checkpoint. The LR was warmed up linearly over the first 15 epochs and then decayed polynomially (exponent 0.9). We compared two recipes, both taken from the fine-tuning trainers released with nnFoundation. \emph{SGD}: peak LR $10^{-3}$, Nesterov momentum 0.99, coupled weight decay $3{\times}10^{-5}$, gradient-norm clipping at 12, and float16 mixed precision. \emph{AdamW}: peak LR $10^{-4}$, $\beta = (0.9, 0.98)$, decoupled weight decay $5{\times}10^{-2}$, and gradient-norm clipping at 1. We made two changes to the released AdamW recipe: training for 300 epochs instead of 150, and bfloat16 instead of float16 mixed precision. Models trained from scratch used the same recipes with a higher peak LR ($10^{-2}$ under SGD and $3{\times}10^{-4}$ under AdamW).

\paragraph{Evaluation} We report the mean Dice score over all test cases with a tumour or lesion (whole tumour for glioma and meningioma). Where we additionally report the number of detected tumours, or the Dice score over the tumours detected by every run in the comparison, a tumour was counted as detected if Dice $\ge 0.1$ for the case. To compare the two fine-tuning recipes for a given pretraining optimiser (\figureref{fig:seg}), we paired the AdamW and the SGD fine-tune of each pretrained model on each task and training set, and compared their difference with the differences between runs of the same recipe (\sectionref{sec:app-recipes}). To check that the comparison does not depend on the particular training cases for fine-tuning, all fine-tunes were repeated once with a second training set containing no overlapping patients with the first set (\figureref{fig:seg-draw2}).

\subsubsection{Classification}

\paragraph{Datasets} We examined performance on three binary tasks on T1w images: glioma type on BraTS-GLI \citep{deverdier2024bratsgli} (glioblastoma against astrocytoma or oligodendroglioma; 208 training, 52 validation and 259 test subjects from four sites, stratified by label and site), meningioma grade on BraTS-MEN \citep{labella2024meningiomadata} (WHO grade 2--3 against grade 1; 320 training, 80 validation and 398 test subjects, stratified by label), and Alzheimer's disease (AD) against cognitively normal (CN) on BrainLat \citep{prado2023brainlat} (164 training, 41 validation and 199 test subjects from eight sites, stratified by diagnosis and site). For glioma type, we used one scan per patient (the earliest timepoint) and excluded all patients of one of the five contributing sites, as its non-glioblastoma cases form a separate preprocessing batch with visibly different brain masks, so that the size of the brain mask alone separated the two classes within that site (AUROC 0.977, against 0.47--0.57 elsewhere).

\paragraph{Preprocessing} All images were resampled to 1\,mm isotropic spacing, and one $192^3$-voxel window per scan was placed around the brain. The released BraTS images are already skull-stripped, and we applied z-score normalisation over the brain voxels. The BrainLat images were not skull-stripped -- intensities were z-scored over a head mask (an intensity threshold that includes the skull), and the $192^3$ window was centred on the brain using an HD-BET brain mask \citep{isensee2019hdbet}. The augmentations of nnU-Net were applied during training.

\paragraph{Fine-tuning recipes} A linear head was placed on the globally pooled output of stage 5, and the whole network was fine-tuned with AdamW (LR $3{\times}10^{-4}$, weight decay $10^{-2}$) for 5,000 steps with an effective batch size of 32, linear warm-up over the first 500 steps and cosine decay, using a binary cross-entropy loss. The checkpoint with the best validation AUROC was evaluated once on the test subjects. Each plain-skip model and each reference model was fine-tuned with three random seeds, and we report the area under the receiver operating characteristic curve (AUROC) of each fine-tune. For BrainLat, we report the mean of the within-site AUROCs over the test sites with at least five subjects of each class -- otherwise, site would be a confounding factor, as the class ratio varies across sites. 

\paragraph{Redrawn deep stages} To separate the scale of the deep stages from their pretrained content, we fine-tuned two modified versions of the pretrained encoders. In the \emph{redrawn} version, every convolutional weight tensor of stages 4 and 5 (and every convolutional bias) was replaced by a random Gaussian tensor rescaled to the norm of the tensor it replaces, while the InstanceNorm gains and biases were retained. In the \emph{AdamW-scale} version, stages 4 and 5 of an SGD-pretrained encoder (or of nnFoundation$_\text{CNN}$) were replaced by those of the redrawn AdamW-pretrained encoder, including its InstanceNorm gains and biases, which gives the encoder random deep stages at the scale that AdamW pretraining produces. These experiments seek to answer two questions: (i) is the pretrained content of the deep stages useful for classification, and (ii) if there are differences in classification performance between the AdamW- and SGD-pretrained encoders, whether this is simply due to the scale of the deep stages after pretraining.

\paragraph{Linear probing} The encoder was frozen and a class-balanced logistic regression was fitted on its standardised features of the training cases, and then AUROC is reported for test cases (as in the classification fine-tuning experiments). The regularisation hyperparameter was selected based on validation AUROC from four tested values, [0.001, 0.01, 0.1, 1].
We probed two feature sets (\tableref{tab:cls-probe}): 1) the globally pooled stage-5 features and 2) the approach from the nnFoundation released code\footnote{\url{https://github.com/MIC-DKFZ/nnssl\#frozen-embeddings}},
 in which the outputs of stages 1, 2 and 3 are each averaged within eight octants (i.e., we obtain a grid of $2\times 2\times 2$ for the 3D volume), flattened, and concatenated (3,584 features). 

\subsection{Compute}

Experiments were run on NVIDIA B200 GPUs. Pretraining for 250,000 steps took approximately 30 hours on a single GPU, a 300-epoch segmentation fine-tune 6 hours, and a classification fine-tune 4 hours.

\clearpage
\section{Additional results}
\label{sec:app-results}

\subsection{Update size under SGD and AdamW}
\label{sec:app-updates}

SGD with momentum $\mu$ and coupled weight decay changes a weight $w$ with loss gradient $g_t$ at step $t$ by
\begin{equation}
  \label{eq:sgd-update}
  v_t = \mu\,v_{t-1} + g_t + \lambda w, \qquad \Delta w = -\eta_t\,v_t,
\end{equation}
where $\eta_t$ is the LR, $\lambda$ the weight decay rate and $v_t$ the momentum buffer. Where gradients become vanishingly small, weight decay therefore dominates. Moreover, the momentum amplifies the weight decay term by a factor of $1/(1-\mu)$ (100 for $\mu = 0.99$), whereas the gradient term is amplified only where its direction is consistent across steps.

AdamW \citep{loshchilov2019adamw}, with decoupled weight decay, changes the weight by
\begin{equation}
  \label{eq:adamw-update}
  \Delta w = -\eta_t\left(\frac{\hat{m}_t}{\sqrt{\hat{v}_t}} + \lambda w\right),
\end{equation}
where $\hat{m}_t$ and $\hat{v}_t$ are bias-corrected running averages of $g_t$ and $g_t^2$, respectively, and we omit the small constant that is added to the denominator for numerical stability. Here the momentum is the average $\hat{m}_t$, which has the size of a typical gradient and is not enlarged as under SGD. AdamW applies this update to each weight separately. The ratio $\hat{m}_t/\sqrt{\hat{v}_t}$ is at most of order one whatever the size of the gradient, so each step moves a weight by up to $\eta_t$, and by close to $\eta_t$ when the gradient of that weight keeps its sign and size over successive steps. The relative change of a weight, of order $\eta_t/|w|$, is therefore largest for the smallest weights. The weight decay term is applied outside the running averages, so momentum does not enlarge it.

\subsection{Gradient size and weight decay early in pretraining}
\label{sec:app-gradients}

\begin{figure}[!b]
\floatconts
  {fig:grad-start}
  {\caption{Relative gradient $\|g\|/\|w\|$ of the convolution weights of each encoder stage early in pretraining, by optimiser and type of skip connection. Markers show the median of five single-batch gradients at steps 1,500--3,500 (after the 1,000-step warm-up of AdamW); whiskers show the range. The dotted line marks the weight decay rate $\lambda = 3{\times}10^{-5}$ of SGD.}}
  {\includegraphics[width=0.9\linewidth]{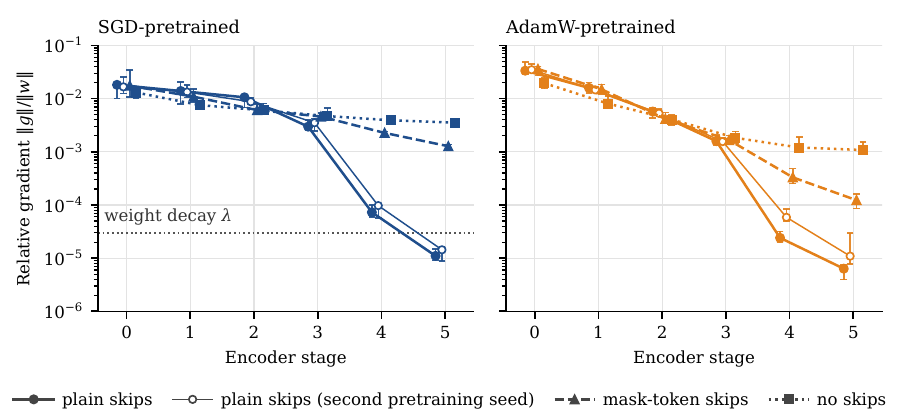}}
\end{figure}

To see why the deepest stage dies, we compared each stage's gradient with weight decay early in pretraining (\figureref{fig:grad-start}). Under SGD with coupled weight decay $\lambda$ (\equationref{eq:sgd-update}), the gradient outweighs the decay only when $\|g\|/\|w\| > \lambda$. With plain skips, the relative gradient reaching stage 5 was approximately $0.4\lambda$ early in pretraining, while the stage-5 gradients for models trained with mask-token skips and without skips were much stronger and approached the gradient scale in earlier stages. Moreover, this comparison does not take momentum into account, which favours the weight decay term further. The AdamW-pretrained model with plain skips received a similarly small gradient in stage 5, but this is mitigated by AdamW's normalisation of the gradient by the root of its second moment, and decoupled weight decay.

\subsection{InstanceNorm and the stage-5 weights of nnFoundation$_\text{CNN}$}
\label{sec:app-instancenorm}

The stage-5 weights of nnFoundation$_\text{CNN}$ did not move under SGD fine-tuning, in contrast to the SGD-pretrained weights of our own models (\sectionref{sec:res-finetuning_motion}). Each convolutional layer in the ResEnc-L encoder is followed by an InstanceNorm layer, which normalises the output of every channel by the mean $\mathrm{E}[x]$ and variance $\mathrm{Var}[x]$ over the spatial dimensions, and then applies a learned gain $\gamma$ and bias $\beta$: 

\begin{equation}
  \label{eq:instancenorm}
  y = \frac{x - \mathrm{E}[x]}{\sqrt{\mathrm{Var}[x] + \epsilon}}\,\gamma + \beta
\end{equation}
with $\epsilon=10^{-5}$. The convolution weights in stage 5 of nnFoundation$_\text{CNN}$ are of such low magnitude that the variance of their outputs is orders of magnitude below $\epsilon$, so that $x-\mathrm{E}[x]$ is effectively scaled by a fixed $\gamma/\sqrt{\epsilon}$. Given the small gains ($\gamma = 8.1{\times}10^{-5}$) and convolution weights (RMS $5{\times}10^{-7}$, i.e., their initial scale multiplied by $8.1{\times}10^{-5}$) in nnFoundation$_\text{CNN}$, both sets of parameters receive vanishingly small gradients, and so they do not move. We tested this with targeted experiments: setting $\epsilon=10^{-30}$, resetting the InstanceNorm gains to 1.0 in stage 5 (while keeping the convolution weights unchanged), or re-initialising the convolution weights in stage 5 at He-scale (while keeping the InstanceNorm gains unchanged). Increasing only the gain resulted in larger gradients on the convolution weights, and a larger convolution weight scale resulted in larger gradients for the InstanceNorm gains. Moreover, setting $\epsilon=10^{-30}$ resulted in the gradients for both the convolution weights and the InstanceNorm gains increasing by approximately ten orders of magnitude.

\subsection{Patch size and voxel spacing}
\label{sec:app-patchgrid}

\tableref{tab:patchgrid} shows the effect of patch size and voxel spacing with short pretraining runs (25,000 steps). The only configuration that led to learned structure in the stage 4 convolutional weights of an SGD-pretrained model with plain skips is with the largest patch size of $256^3$ voxels with 0.5\,mm isotropic spacing. However, this is partly due to the short schedule -- in the longer pretraining runs presented in \figureref{fig:scale}, we can see that the stage-4 weights did indeed gain structure under SGD pretraining with $160^3$ voxel patches at 1\,mm isotropic resolution (the OpenMind recipe). Nonetheless, these results provide some evidence that patch size and resolution have an impact on how quickly the deep stages learn, and future runs with larger patches and high resolution volumes may benefit from the deepest stage of ResEnc-L.

\begin{table}[htbp]
\floatconts
  {tab:patchgrid}
  {\caption{Median structure index for stage 4 / stage 5 after SGD pretraining with plain skips on a shortened
  schedule (25k steps on 4{,}000 T1w volumes), by patch size and spacing (isotropic). A random matrix has a structure index of 1, whereas a value higher than 1 indicates some learned structure.}}
  {\setlength{\tabcolsep}{6pt}%
  \begin{tabular}{@{}lcccc@{}}
  \toprule
  & \multicolumn{4}{c}{Patch size (voxels)} \\
  \cmidrule(l){2-5}
  Spacing & $64^3$ & $128^3$ & $192^3$ & $256^3$ \\
  \midrule
  1\,mm & 1.0 / 1.0 & 1.0 / 1.0 & 1.0 / 1.0 & 1.0 / 1.0 \\
  0.5\,mm & 1.0 / 1.0 & 1.0 / 1.0 & 1.0 / 1.0 & \textbf{6.9} / 1.0 \\
  \bottomrule
  \end{tabular}}
\end{table}

\subsection{Paired comparison of fine-tuning recipes}
\label{sec:app-recipes}

For each pretrained model and training set, we took the difference in mean Dice between the AdamW and the SGD fine-tune (\tableref{tab:recipe-case}). Each task has four such pairs per pretraining optimiser (two pretraining seeds and two training sets). The fine-tunes on the second training set are shown in \figureref{fig:seg-draw2}. As a reference for run-to-run variation, we computed the same difference between the two pretraining seeds of an identical pretraining and fine-tuning recipe on the same training set, and report the largest absolute value. For meningioma, we also give the difference over the scans in which both runs detected the tumour (Dice of at least 0.1), and the number of tumours that each run missed (\tableref{tab:recipe-men}).

\begin{figure}[!htb]
\floatconts
  {fig:seg-draw2}
  {\caption{Repeat of \figureref{fig:seg} with a second training set that shares no patient with the first; test cases, models and fine-tuning recipes are unchanged.}}
  {\includegraphics[width=0.8\linewidth]{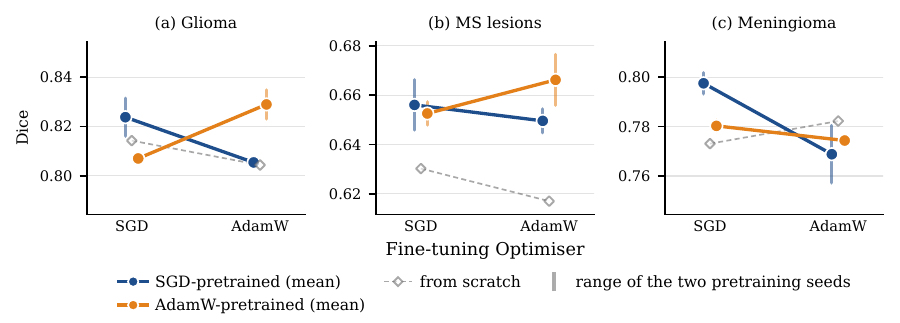}}
\end{figure}

\begin{table}[!htb]
\floatconts
  {tab:recipe-case}
  {\caption{Difference in mean Dice between the AdamW and the SGD fine-tuning recipe (AdamW minus SGD) for each pretrained plain-skip model and training set (Set 1 \& Set 2). \emph{Same recipe}: the largest absolute difference between the two pretraining seeds of an identical recipe on the same training set.}}
  {\setlength{\tabcolsep}{4pt}%
  \begin{tabular}{@{}llccccc@{}}
  \toprule
   & & \multicolumn{2}{c}{Pretraining seed 1} & \multicolumn{2}{c}{Pretraining seed 2} & \multirow{2}{*}[-0.5ex]{\shortstack{Same\\recipe}} \\
  \cmidrule(lr){3-4}\cmidrule(lr){5-6}
  Task & Pretraining & Set 1 & Set 2 & Set 1 & Set 2 & \\
  \midrule
  \multirow{2}{*}{Glioma} & AdamW & $+0.009$ & $+0.028$ & $+0.013$ & $+0.016$ & 0.012 \\
   & SGD & $+0.002$ & $-0.027$ & $-0.012$ & $-0.009$ & 0.015 \\
  \addlinespace
  \multirow{2}{*}{MS lesions} & AdamW & $+0.033$ & $+0.019$ & $+0.029$ & $+0.008$ & 0.021 \\
   & SGD & $-0.007$ & $-0.021$ & $+0.018$ & $+0.009$ & 0.021 \\
  \addlinespace
  \multirow{2}{*}{Meningioma} & AdamW & $+0.034$ & $-0.008$ & $-0.015$ & $-0.004$ & 0.036 \\
   & SGD & $+0.008$ & $-0.013$ & $-0.030$ & $-0.045$ & 0.042 \\
  \bottomrule
  \end{tabular}}
\end{table}

\begin{table}[!htb]
\floatconts
  {tab:recipe-men}
  {\caption{Meningioma: detection and segmentation under the two fine-tuning recipes, for each pretrained plain-skip model and training set. \emph{Missed}: tumours with a Dice below 0.1, of 500. \emph{Detected by both}: difference in mean Dice (AdamW minus SGD) over the scans in which neither run missed the tumour.}}
  {\setlength{\tabcolsep}{4pt}%
  \begin{tabular}{@{}llcccc@{}}
  \toprule
   & & \multicolumn{2}{c}{Pretraining seed 1} & \multicolumn{2}{c}{Pretraining seed 2} \\
  \cmidrule(lr){3-4}\cmidrule(lr){5-6}
  Measure & Pretraining & Set 1 & Set 2 & Set 1 & Set 2 \\
  \midrule
  \multirow{2}{*}{\shortstack[l]{Missed,\\AdamW / SGD fine-tuning}} & AdamW & 45 / 39 & 56 / 42 & 67 / 40 & 56 / 42 \\
   & SGD & 50 / 65 & 46 / 47 & 59 / 39 & 65 / 46 \\
  \addlinespace
  \multirow{2}{*}{\shortstack[l]{Dice difference,\\detected by both}} & AdamW & $+0.040$ & $+0.005$ & $+0.017$ & $+0.008$ \\
   & SGD & $-0.012$ & $-0.015$ & $-0.003$ & $-0.021$ \\
  \bottomrule
  \end{tabular}}
\end{table}

\clearpage
\subsection{Downstream results for mask-token and no-skip models}
\label{sec:app-altdecoders}

\tableref{tab:alt-seg} and \tableref{tab:alt-cls} report segmentation and classification fine-tuning results for the models pretrained with mask-token skips or without skips, next to the plain-skip model pretrained with the same optimiser. 

\begin{table}[htb]
\floatconts
  {tab:alt-seg}
  {\caption{Segmentation fine-tuning of the models pretrained with each type of skip connection: mean Dice over all test cases, as in \figureref{fig:seg}, with one fine-tuning run per pretrained model. Mask-token and no skips: a single pretraining run. Plain skips: mean over the two pretraining seeds, with the two values as a range in square brackets on the line below. \emph{Mean}: the unweighted mean over the three tasks.}}
  {\setlength{\tabcolsep}{4pt}%
  \begin{tabular}{@{}clcccc@{}}
  \toprule
  Pretraining & Skips & Glioma & Meningioma & MS lesions & Mean \\
  \midrule
  \multicolumn{6}{c}{Fine-tuned with \textbf{SGD}} \\
  \midrule
   & None & 0.832 & 0.774 & 0.688 & 0.765 \\
  SGD& Mask-token & 0.835 & 0.774 & 0.709 & 0.772 \\
   & Plain & 0.836 & 0.756 & 0.680 & 0.757 \\
   & & [0.834--0.838] & [0.735--0.777] & [0.670--0.691] & [0.753--0.762] \\
  \addlinespace[10pt]
   & None & 0.814 & 0.744 & 0.650 & 0.736 \\
  AdamW& Mask-token & 0.819 & 0.740 & 0.621 & 0.727 \\
   & Plain & 0.823 & 0.744 & 0.668 & 0.745 \\
   & & [0.819--0.826] & [0.737--0.751] & [0.667--0.668] & [0.744--0.746] \\
  \midrule
  \multicolumn{6}{c}{Fine-tuned with \textbf{AdamW}} \\
  \midrule
   & None & 0.834 & 0.697 & 0.695 & 0.742 \\
  SGD& Mask-token & 0.835 & 0.730 & 0.680 & 0.748 \\
   & Plain & 0.831 & 0.745 & 0.686 & 0.754 \\
   & & [0.826--0.837] & [0.742--0.747] & [0.684--0.688] & [0.754--0.754] \\
  \addlinespace[10pt]
   & None & 0.839 & 0.751 & 0.700 & 0.763 \\
  AdamW& Mask-token & 0.838 & 0.739 & 0.693 & 0.757 \\
   & Plain & 0.834 & 0.754 & 0.698 & 0.762 \\
   & & [0.832--0.835] & [0.735--0.772] & [0.697--0.700] & [0.755--0.769] \\
  \bottomrule
  \end{tabular}}
\end{table}

\begin{table}[!t]
\floatconts
  {tab:alt-cls}
  {\caption{Classification fine-tuning of the models pretrained with each type of skip connection: test AUROC as in \figureref{fig:cls}. Mask-token and no skips: a single fine-tune of a single pretraining run. Plain skips: mean and range over six fine-tunes (three fine-tuning seeds for each of the two pretraining seeds), as in \figureref{fig:cls}.}}
  {\begin{tabular}{@{}clccc@{}}
  \toprule
  Pretraining & Skips & Glioma type & Meningioma grade & AD vs CN \\
  \midrule
   & None & 0.779 & 0.667 & 0.748 \\
  SGD & Mask-token & 0.751 & 0.581$^\ast$ & 0.672 \\
   & Plain & 0.768 [0.709--0.799] & 0.737 [0.675--0.792] & 0.710 [0.645--0.769] \\
  \addlinespace[10pt]
   & None & 0.809 & 0.713 & 0.720 \\
  AdamW & Mask-token & 0.814 & 0.766 & 0.658 \\
   & Plain & 0.842 [0.819--0.866] & 0.755 [0.702--0.783] & 0.772 [0.740--0.824] \\
  \bottomrule
  \end{tabular}\par\smallskip
  \parbox{\linewidth}{\raggedright $^\ast$A second fine-tune of this model, with a different fine-tuning seed, reached 0.712.}}
\end{table}

\subsection{Linear probes on frozen encoders}
\label{sec:app-probes}

\tableref{tab:cls-probe} reports the linear probes for all pretrained models.

\begin{table}[htbp]
\floatconts
  {tab:cls-probe}
  {\caption{Linear probes on frozen encoders for all pretrained models (test AUROC; protocol in \sectionref{sec:app-downstream}). \emph{Stages 1--3}: the outputs of stages 1, 2 and 3, each averaged within the eight octants of the input and concatenated. \emph{Stage 5}: the globally pooled output of stage 5. Plain-skip rows are means over the two pretraining seeds. Bold: best value per task. The bootstrap standard deviation of each value is approximately 0.03 for glioma type and meningioma grade and 0.05--0.08 for AD vs CN. \emph{Mean}: unweighted mean over the three tasks.}}
  {\setlength{\tabcolsep}{4pt}%
  \begin{tabular}{@{}lcc@{\hspace{12pt}}cc@{\hspace{12pt}}cc@{\hspace{12pt}}cc@{}}
  \toprule
  & \multicolumn{2}{c}{Glioma type} & \multicolumn{2}{c}{Mening. grade} & \multicolumn{2}{c}{AD vs CN} & \multicolumn{2}{c}{Mean} \\
  \cmidrule(lr){2-3}\cmidrule(lr){4-5}\cmidrule(lr){6-7}\cmidrule(lr){8-9}
  & Stages & Stage & Stages & Stage & Stages & Stage & Stages & Stage \\
  Pretraining & 1--3 & 5 & 1--3 & 5 & 1--3 & 5 & 1--3 & 5 \\
  \midrule
  Random initialisation & 0.776 & 0.714 & 0.717 & 0.575 & 0.614 & 0.503 & 0.702 & 0.597 \\
  \addlinespace
  AdamW, plain skips & 0.817 & 0.801 & 0.791 & 0.758 & 0.582 & 0.596 & 0.730 & 0.718 \\
  AdamW, mask-token & 0.807 & 0.816 & 0.742 & 0.706 & 0.600 & \textbf{0.710} & 0.716 & 0.744 \\
  AdamW, no skips & 0.795 & 0.701 & \textbf{0.792} & 0.744 & 0.585 & 0.493 & 0.724 & 0.646 \\
  \addlinespace
  SGD, plain skips & \textbf{0.822} & 0.806 & 0.777 & 0.703 & 0.596 & 0.596 & 0.732 & 0.702 \\
  SGD, mask-token & 0.810 & 0.757 & 0.772 & 0.713 & 0.612 & 0.663 & 0.732 & 0.711 \\
  SGD, no skips & 0.819 & 0.713 & 0.733 & 0.664 & 0.607 & 0.526 & 0.720 & 0.635 \\
  \addlinespace
  nnFoundation CNN & 0.816 & 0.680 & 0.772 & 0.614 & 0.659 & 0.476 & \textbf{0.749} & 0.590 \\
  \bottomrule
  \end{tabular}}
\end{table}

\end{document}